\documentclass[11pt]{article}
\PassOptionsToPackage{hyphens}{url}
\usepackage[preprint]{acl}
\usepackage{times}
\usepackage{latexsym}
\usepackage{amsmath}
\usepackage{amssymb}
\usepackage[T1]{fontenc}
\usepackage[utf8]{inputenc}
\usepackage{microtype}
\usepackage{inconsolata}
\usepackage{graphicx}
\newcommand{\timingfigurefile}{_figs/eacl-timeliness-4e634f936c63.pdf}
\newcommand{\applicationfigurefile}{_figs/eacl-application-164318bf3da6.pdf}
\newcommand{\corpusfigurefile}{_figs/eacl-corpus-5c3577619b82.pdf}

\usepackage{booktabs}

\makeatletter
\IfPackageAtLeastTF{lineno}{2026/02/16}{%
  \IfPackageAtLeastTF{lineno}{2026/02/17}{}{%
    \IfFormatAtLeastTF{2025-06-01}{%
      \RemoveFromHook{build/column/before}[lineno]%
      \AddToHook{build/column/after}[lineno]{%
        \setbox\@outputbox \vbox to\ht\@outputbox{%
          \boxmaxdepth \@maxdepth
          \protected@write\@auxout{}{%
            \string\def\string\@LN@column{\if@firstcolumn1\else2\fi}%
          }%
          \unvbox\@outputbox
        }%
      }%
    }{}%
  }%
}{}%
\makeatother

\title{The Law in Force, Not Yet Online: A Staged Evaluation of German Legislative Consolidation}

\author{
  \textbf{Max Prior}\hspace{1.6em}\textbf{Felix Fricke}\hspace{1.6em}\textbf{Niklas Wais} \\[1.5pt]
  \textbf{Julius Vernie}\hspace{1.6em}\textbf{Matthias Grabmair} \\[5pt]
  Technical University of Munich, Garching near Munich, Germany \\[2.5pt]
  {\small\texttt{\{max.prior, f.fricke, niklas.wais, julius.vernie, matthias.grabmair\}@tum.de}}
}

\begin{document}
\maketitle

\begin{abstract}
Legal analysis requires the statute text in force on the relevant date. In Germany, amendment laws specify changes, while Laws on the Internet (LotI) publishes consolidated texts that may update late. We link 1,862 amendment units from 130 Federal Law Gazette (German: \emph{Bundesgesetzblatt}) documents to changes across 149 dated LotI snapshot pairs of four statutes (June~2019 to July~2025). Among 1,776 units effective on or after publication, LotI still showed old text after the effective date for at least 32.5\% (Income Tax Act 52.5\%, Criminal Code 26.5\%, Commercial Code 9.0\%, Civil Code 6.1\%). Because automatic consolidation is not yet error-free, we target selective automation: our staged large language model (LLM) pipeline records the failing stage of 350 unapplied units for manual completion and applies 1,512 (81.2\%), matching the later snapshot exactly for 1,050 (56.4\%), versus 37.2\% for direct editing with the same LLM without planning or verification and 16.0\% for rules only. Of 462 mismatches, 183 missed provisions or changed extra ones, 35 changed the right ones in the wrong way, and 244 differed in text. Two legally trained authors accepted the pipeline's text in all 196 sampled exact matches and 29 of 104 sampled mismatches, judging 42 errors substantive (51 by at least one).
\end{abstract}

\section{Introduction}
A correct legal answer depends on the law that applied at the time the question refers to \citep{prior2026askingoldfrienddiagnosing}. Applying an outdated version of a legal rule can lead to a different outcome. The Higher Administrative Court of Baden-W\"urttemberg, Germany, reopened a Freiburg stadium case after applying an outdated regulation. During the affected rest periods, the old noise limits were 5~dB(A) lower than those in force \citep{suliak2019stadion,vghbw2020stadion}. Such errors can impose additional litigation costs and undermine public trust in the administration and judiciary. Reliable question answering about statutes therefore requires the text of each statute as it was in force on the relevant date. More broadly, temporal legal information systems model legal texts, rules, and associated metadata as evolving, time-indexed resources rather than as static documents \citep{palmirani2012rules}; in case law, large language models (LLMs) likewise struggle to identify when a later decision overrules an earlier precedent \citep{zhang2025precedentoverruled}.

The Federal Law Gazette is the authoritative source in which German federal laws are officially published \citep{bundesgesetzblatt-platform}. Some are \emph{amendment laws}, each published as one document of the Federal Law Gazette: they state changes to existing statutes without republishing the changed statute. The text of a statute with the changes applied is its \emph{consolidated text}. The German federal government publishes Laws on the Internet (German: \emph{Gesetze im Internet}; LotI), which provides non-authoritative consolidated texts but no version history. We call a single instruction of an amendment law an \emph{amendment unit}, or \emph{unit} for short. A unit \emph{enters into force} on its \emph{effective date}. A public archive saves dated copies of the LotI texts, which we call \emph{snapshots}.

We ask two research questions. \textbf{RQ1:} Does LotI show the change of an amendment unit by the end of the unit's effective date? \textbf{RQ2:} How well does our staged pipeline reproduce these changes compared with simpler baselines, and where does it fail? Our contributions are threefold.
\begin{enumerate}
\item We construct a manually reviewed dataset linking amendment units and their effective dates from Federal Law Gazette documents to the changes observed between LotI snapshots.
\item We measure how often LotI updates late and bound the delay.
\item We evaluate our staged pipeline with two LLMs against withheld later snapshots and compare it with two baselines, recording where processing stopped for unapplied units and analyzing why some applied units did not match exactly.
\end{enumerate}

\section{Background}
\subsection{German Legislative Sources and Consolidation}
We refer to the statute that an amendment unit changes as its \emph{target statute}. Although LotI is non-authoritative, it is provided by the Federal Ministry of Justice \citep{gesetze-im-internet-hinweise} and identified as Germany's main federal legislative information source \citep{matt-etal-2023-legal-portals}.

\subsection{Automated Legislative Consolidation}
Early rule-based work represented amendments as explicit operations over structured legal documents. \citet{arnoldmoore1995amendments} parsed amendment provisions in SGML into formal actions executed as database transactions. For Japanese statutes, \citet{ogawa2008consolidation} split amendment sentences into clauses, mapped them to regular-expression-based action functions, and applied them to XML statutes. Making the change and its target explicit supports deterministic execution, but presupposes machine-readable structure. Because Federal Law Gazette documents are PDFs, their structure must first be reconstructed and each unit matched to its place in the statute.

Other work classifies amendments and extracts structured metadata such as change type, target provision, and inserted or replaced text on Italian and EU legislation \citep{spinosa2009melt,lesmo2013tulsi,fabrizi2021first}. However, these studies evaluate classification and extraction accuracy rather than the resulting consolidated statute text.

\citet{garofalakis2016greek} convert post-2004 Greek official gazette PDFs to XML, extract amendment targets and operations with regular expressions, and apply them chronologically, without comparing effective dates with portal visibility or evaluating outputs quantitatively against unseen later versions. Recent work uses LLMs. \citet{etcheverry-etal-2024-algorithm} evaluate end-to-end consolidation on triplets of initial versions, amendments, and reference versions after splitting amending text into single modifications, though context-window limits excluded over half of the amendments. Closest to our work, \citet{prior-etal-2025-risks} extract amendment information from German Federal Law Gazette PDFs, apply amendments to LotI statutes, and evaluate single- and multi-step consolidation chains. Their framework achieves high lexical and semantic similarity but much lower exact-match rates, with legally relevant deviations in expert review. Their exact-match rates refer to entire amended sections. A section can contain changes from several amendment units, so these rates are not directly comparable with our unit-level scores.

\begin{figure*}[t]
    \centering
    \includegraphics[width=\linewidth]{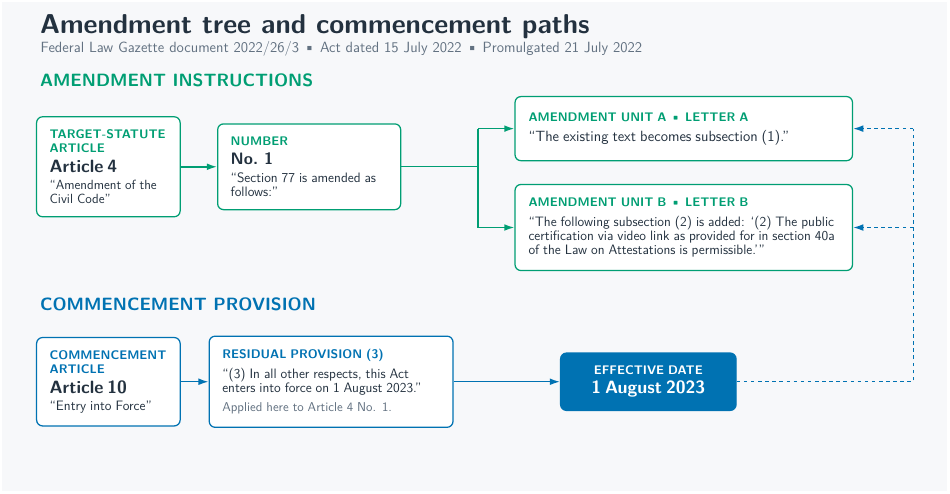}
    \caption{Amendment tree for Federal Law Gazette document~2022/26/3 (year, issue and document number; Part~I, p.~1146).}
    \label{fig:amendment_tree}
\end{figure*}

\subsection{Differences from Previous Work}
Because prior systems do not achieve error-free consolidation from PDF gazettes, we target \emph{selective automation}: leaving units where a stage fails for human completion while diagnosing errors in applied ones. Our approach differs from previous systems in three ways. First, we distinguish when a unit takes effect from when its change becomes visible on LotI. Second, the pipeline proposes changes, called \emph{operations}, for each unit; operations that must succeed together form an \emph{execution batch}, or \emph{batch} for short, and if any fails, the pipeline discards that batch. Third, we record where each unapplied unit stopped and analyze why applied units did not match exactly.

\section{Methodology}
Sections~\ref{sec:tree} and~\ref{sec:linking} build our dataset from amendment-law and statute trees, and Section~\ref{sec:batch} describes our staged consolidation pipeline.

\subsection{Amendment Tree}\label{sec:tree}
We converted each Federal Law Gazette PDF into Markdown with numbered lines, used an LLM to organize its articles and parts into an \emph{amendment tree} linked to those line numbers, and manually reviewed and corrected the result. Figure~\ref{fig:amendment_tree} shows selected paths for document~2022/26/3: Articles~1-9 (only Article~4 is shown) contain instructions modifying statutes, whereas Article~10 sets when they enter into force. Quoted passages are translations; uppercase headings, grey text and arrows are our annotations.

Sections are the numbered parts of a statute. Along the solid green path in Figure~\ref{fig:amendment_tree}, Article~4 targets the Civil Code and No.~1 (ending in a colon) introduces two child instructions for Section~77, each a separate \emph{amendment unit}: Letter~a turns Section~77's text into Subsection~(1), and Letter~b adds Subsection~(2).

Each unit takes its effective date from a \emph{commencement provision}, the part of the amendment law that sets the effective date. In Figure~\ref{fig:amendment_tree}, the blue path leads to Article~10(3), a residual commencement provision setting 1~August~2023 for everything in the amendment law without a separate date, so unit~A (Letter~a) and unit~B (Letter~b) enter into force on 1~August~2023.

\begin{figure*}[t]
    \centering
    \includegraphics[width=\linewidth]{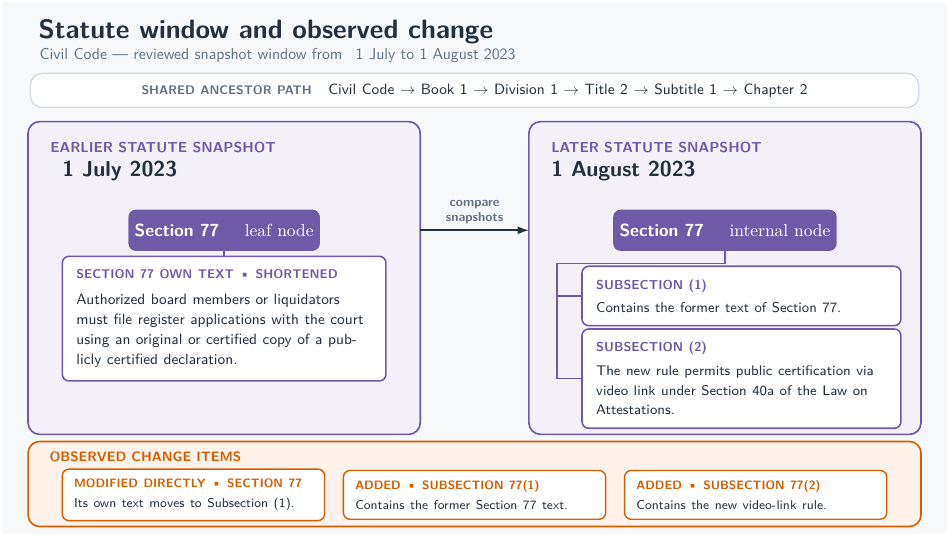}
    \caption{Statute window and observed change items for Civil Code Section~77, 1~July to 1~August~2023.}
    \label{fig:statute_tree}
\end{figure*}

\subsection{Linking Amendment Units to Observed Changes}\label{sec:linking}
Each snapshot of a statute is an XML file represented as a \emph{statute tree}, whose nodes are statute parts such as books, sections and subsections. Each node's full \emph{path} from the root identifies it across snapshots and in the pipeline output. Figure~\ref{fig:statute_tree} compares the Civil Code snapshots saved on 1~July and 1~August~2023 for Section~77, whose path extends \emph{Civil Code $\rightarrow$ Book~1 $\rightarrow$ Division~1 $\rightarrow$ Title~2 $\rightarrow$ Subtitle~1 $\rightarrow$ Chapter~2}. In the earlier snapshot, Section~77 is a leaf node with its \emph{own text} (text stored at the node itself rather than its children). In the later snapshot, two new child paths extend Section~77: Subsection~(1) holds the former text of Section~77, and Subsection~(2) holds the new video-link certification rule, growing the subtree from one node to three.

An \emph{observed change item}, or \emph{observed change} for short, records a difference at a specific statute-tree path between two snapshots. Its \emph{change kind} is \emph{added}, \emph{removed} or \emph{modified directly} (meaning the node's own text differs). In Figure~\ref{fig:statute_tree}, Section~77 is modified directly because it loses its own text, while Subsections~77(1) and~77(2) are added.

A \emph{statute window} spans two consecutive retained snapshots of the same statute. We skipped 215 intermediate snapshots across 79 windows because the wording had not changed. Figure~\ref{fig:statute_tree} shows only Section~77; the same statute window may contain observed changes elsewhere in the statute. We obtained dated snapshots from the tags of the \emph{gesetze-im-internet} repository, a public archive of LotI \citep{quantlaw-gii-archive}.\footnote{\url{https://github.com/QuantLaw/gesetze-im-internet/tags}} In a manual review, we examined each amendment unit and linked it to the observed change items it explains, if any. The nodes of these observed changes are the unit's \emph{reviewed targets}. Units with at least one link are \emph{linked}; all others are \emph{unlinked}.

\emph{Snapshot dates.} The archive logged each \emph{check} of LotI, roughly weekly through April~2020 and usually daily thereafter. It saved a snapshot only when the file changed. For checks without a save, we assume the archive fetched the file. Each snapshot records its \emph{build date}, the date LotI generated the text. We classify units in the timing analysis as \emph{late}, \emph{on time} or \emph{undetermined}. A unit is \emph{late} if a check after its effective date still showed the old text. It is \emph{on time} if LotI built the first observed text containing the change by the effective date, assuming publication by the end of the build date. Otherwise, the timing is \emph{undetermined}. The archive may have missed an earlier on-time update, or LotI may have updated late between checks. The share classified as late is a lower bound because we may miss delays between checks and retain undetermined units in the denominator.

\emph{Dataset quality.} Because one author without legal training built the dataset (Sections~\ref{sec:tree} and~\ref{sec:linking}), two legally trained authors (the \emph{annotators}) assessed samples independently (Appendix~\ref{app:annotation}). In Task~1 (300 units), they compared our extracted unit text and effective date with the Federal Law Gazette. In Task~2 (300 pairs), they judged whether a unit targeted a shown statute node. Each task mixed 100 dataset items, 100 cases from pre-review LLM outputs (Task~1) or pipeline target mismatches (Task~2; Section~\ref{sec:batch}), and 100 errors added on purpose. Both confirmed 99/100 dataset texts, 99/100 dates and 97/100 targets, agreeing on 291/300 texts (97.0\%, Cohen's $\kappa=0.88$), 295/300 dates (98.3\%, $\kappa=0.97$) and 287/300 targets (95.7\%, $\kappa=0.91$).

The reviewed links support both the timing analysis (Section~\ref{sec:temporal}) and the consolidation evaluation (Sections~\ref{sec:application} and~\ref{sec:baselines}). In each statute window, we apply the linked units to the earlier snapshot and compare the output with the later snapshot, the \emph{reference}, whose text we withhold from all systems (in Figure~\ref{fig:statute_tree}, 1~July~2023 is the input and 1~August~2023 is the reference).

\begin{figure*}[t]
    \centering
    \includegraphics[width=\linewidth]{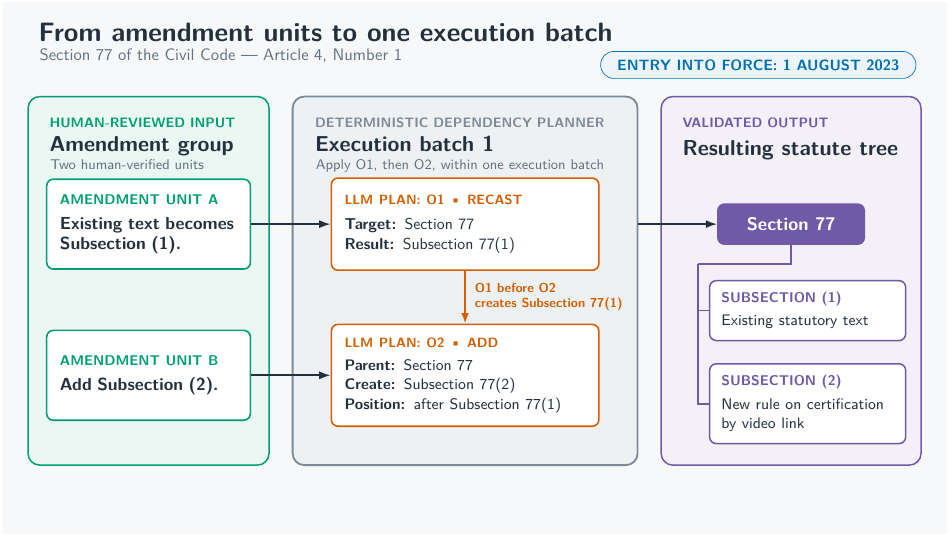}
    \caption{Amendment units to ordered execution batch.}
    \label{fig:6_amendment_units_to_batch}
\end{figure*}

\subsection{From Amendment Units to Execution Batches}\label{sec:batch}
Figure~\ref{fig:6_amendment_units_to_batch} follows units~A and~B through the pipeline (unit~A modifies Section~77 and adds Subsection~77(1); unit~B adds Subsection~77(2)). The pipeline processes units in five \emph{stages} and records the failing stage for each unapplied unit (Section~\ref{sec:application}).

\emph{Plan generation.} The LLM writes a \emph{plan} for each unit independently, listing operations and the line numbers that specify them. In Figure~\ref{fig:6_amendment_units_to_batch}, operation O1 of unit~A moves the text of Section~77 into a new Subsection~77(1) (a recast), and operation O2 of unit~B adds Subsection~77(2).

\emph{Target lookup.} Units from the same amendment law in a statute window form an \emph{amendment group}, whose plans merge in amendment-law order. Deterministic \emph{target lookup} locates each operation's target node in the current statute tree, using reviewed targets only when supplied (Section~\ref{sec:baselines}).

\emph{Dependency planning.} A deterministic \emph{dependency planner} orders located operations and groups those that must succeed together into batches. Because O2 places Subsection~77(2) after the Subsection~77(1) created by O1, the planner puts them in one batch with O1 first.

\emph{Validation.} For each operation, the LLM writes any new text it requires. Deterministic tests, which we call \emph{validation}, examine the operation on a test copy of the statute tree without the LLM (including XML validity and node relabeling), and a second LLM call, the \emph{verification call}, verifies validated text. Either check can trigger a revision, up to two in total per operation (Appendix~\ref{app:runs}). Only validated text is written to the statute tree; a validated edit kept despite a final verification objection carries a \emph{verification warning}.

\emph{Execution.} The pipeline saves a copy of the statute tree and then executes the batch's operations in order. If O1 and O2 succeed, the validated output is the right-hand tree of Figure~\ref{fig:6_amendment_units_to_batch}. If any operation fails (for example, a malformed LLM reply), the pipeline \emph{rolls back} the entire batch by restoring the saved copy, records the failure, and proceeds to later batches; changes from other successful batches remain.

\begin{figure}[t]
    \centering
    \includegraphics[width=\columnwidth]{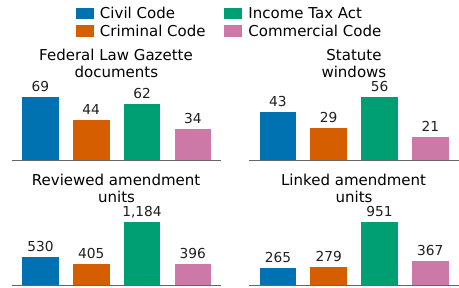}
    \caption{Corpus per target statute: Federal Law Gazette documents that amend it, statute windows, reviewed amendment units, and linked units. The Income Tax Act contributes about half of the 1,862 linked units (951), so we report results per statute.}
    \label{fig:data}
\end{figure}

\section{Data}\label{sec:data}
Our corpus covers four frequently amended statutes: the Civil Code, Criminal Code, Income Tax Act, and Commercial Code. It comprises 184 Federal Law Gazette documents published from February~2017 to December~2025. The 149 statute windows used for evaluation span June~2019 to July~2025, the \emph{observed period}. We include documents published before 2019 because amendment units can enter into force years after publication and fall within the observed period. Because one document can amend multiple statutes, Figure~\ref{fig:data} counts each document per amended statute (summing to 209 rather than 184). We linked 1,862 of the 2,515 reviewed amendment units (74.0\%); the linked units come from 130 Federal Law Gazette documents across 149 statute windows.

\emph{Unlinked units.} Lateness is measured only for linked units. Of the 653 unlinked units, 621 entered into force outside the observed period (536 before the first snapshot, 85 after the last), eight changed only the Civil Code's table of contents, five spanned two statute windows, and one other has no effective date. From the remaining 18, eight were online on time, but their observed changes had been incorrectly linked to other units. Nine needed no change on LotI during the observed period, for example because they were repealed before entering into force or amended only a superseded version of the statute. The last one could not be assessed because its unit text is missing.

We release our reviewed dataset, the staged pipeline, both baselines and all result tables.\footnote{\url{https://github.com/TUMLegalTech/law_consolidation/releases/tag/v1.0.0}} Appendix~\ref{app:runs} details all runs.

\section{Experiments}\label{sec:experiments}
\begin{figure}[t]
\centering
\includegraphics[width=\columnwidth]{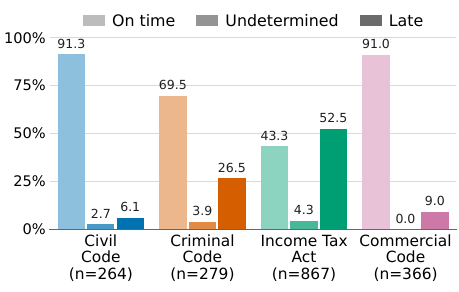}
\caption{Lateness: for each statute, the bars show the percentage of units classified as on time, undetermined or late (Section~\ref{sec:linking}). The Income Tax Act had the highest share of late units (52.5\%).}
\label{fig:timeliness}
\end{figure}

\subsection{Timing Analysis}\label{sec:temporal}
Because LotI shows only current consolidated text, the timing analysis uses the archived snapshots. We exclude 86 of the 1,862 linked units whose effective date precedes publication of their amendment law, leaving 1,776 units; Sections~\ref{sec:application} and~\ref{sec:baselines} use all 1,862 units. Under the classification of Section~\ref{sec:linking}, for instance, a Commercial Code unit effective on 21~July~2019 had its new text built by LotI that evening and first saved by the archive on 24~July; it counts as on time by its build date. Appendix~\ref{app:timing} details the archive's check frequency.

Of the 1,776 units, 1,143 were on time, 55 were undetermined and 578 were late (32.5\%). Under the build-date assumption, at most 35.6\% were late if all 55 undetermined units were late. The Income Tax Act accounts for nearly half the units and has the highest late share (52.5\%, Figure~\ref{fig:timeliness}), followed by the Criminal Code (26.5\%), Commercial Code (9.0\%) and Civil Code (6.1\%). A late unit's \emph{delay} runs from its effective date until LotI shows its change; across all 578 late units, the median delay lies between 3 and 7 calendar days using build dates (save-date bounds in Appendix~\ref{app:timing}). Even for the 1,467 units where checks on consecutive calendar days in Germany showed first the old and then the new text without a gap, 392 (26.7\%) were late (Income Tax Act 44.2\%, Criminal Code 28.1\%, Commercial Code 3.4\%, Civil Code 6.0\%).

\subsection{Applying Amendment Units to Statutes}\label{sec:application}
A \emph{run} processes all 1,862 units once. In the \emph{main run}, all LLM calls used a locally hosted Qwen3.6-35B-A3B instance \citep{qwen2026qwen36fp8} (\emph{Qwen}) with sampling seed~0. The \emph{token limit} (maximum tokens per LLM reply) was 16,384 for plans or new text and 4,096 for verification, with no time limit. Inputs are public Federal Law Gazette amendment laws and archived LotI snapshots.

A unit's operations may span several batches. A unit is \emph{applied} only if it has at least one operation and every batch containing one of its operations succeeds; otherwise it is \emph{unapplied}, even if changes from successful batches remain. Application alone does not establish correctness.

We score each applied unit against the reference on three criteria, illustrated with unit~B in Figure~\ref{fig:6_amendment_units_to_batch}. First, the unit's \emph{target set} collects all nodes recorded by its operations that were added, removed, or modified directly in the window's final output. Recorded nodes outside its reviewed targets that are reviewed targets of another applied unit in the same window are instead scored with that unit (Appendix~\ref{app:runs}). The target set must be non-empty and equal the unit's reviewed targets (for unit~B, Subsection~77(2), since Section~77 and Subsection~77(1) are scored with applied unit~A). Second, each node in the target set must have the same change kind as in the reference (Subsection~77(2) \emph{added}, not \emph{removed} or \emph{modified directly}). Third, each added or directly modified node in the target set must have own text matching the reference after whitespace normalization, including when both are empty (as on Section~77 for unit~A); units that only remove nodes have no new text to compare. Meeting all three criteria yields an \emph{exact match}; any other applied unit is a \emph{mismatch}.

\begin{figure}[!htb]
    \centering
    \includegraphics[width=\columnwidth]{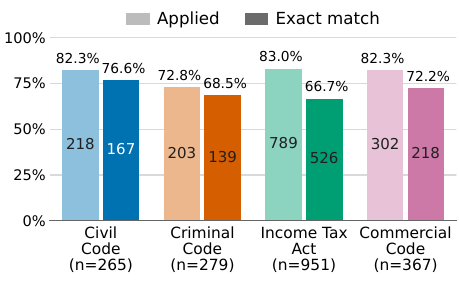}
    \caption{Results by statute. Light bars show the percentage of a statute's units that were applied. Dark bars show the percentage of a statute's applied units that were exact matches. Numbers inside the bars give counts. For the Civil Code, 218 of 265 units were applied, and 167 of these 218 were exact matches.}
    \label{fig:4_application_outcomes_by_statute}
\end{figure}

The pipeline applied 1,512 units (81.2\%) and recorded where the other 350 (18.8\%) failed (Figure~\ref{fig:4_application_outcomes_by_statute}, Table~\ref{tab:stages}). Plan generation rejected 89 plans, mostly for naming unsupported targets such as chapters or headings (65) or citing nonexistent line numbers (20; Appendix~\ref{app:runs}). Target lookup failed for 63 units because the pipeline could not locate a node named by an operation. For 21 other units, the dependency planner found no safe way to apply the operations together. We grouped 113 units under validation, including empty statute context when prompting for new text, LLM requests for review and failed tests such as invalid XML. During execution, the token limit stopped 24 units (82.3\% applied excluding them); raising it to the rest of the 262,144-token context window (\emph{largest token limit} in Table~\ref{tab:runs}; Appendix~\ref{app:runs}) achieved no higher application or exact-match rate. Batch rollbacks affected another 38 after a malformed reply (37) or XML error (one), and two units produced no change.

\begin{table*}[t]
\centering\small
\begin{tabular}{@{}lr r@{\hspace{0.45em}[}r@{,\hspace{0.35em}}r@{]\hspace{1.4em}} r@{\hspace{0.45em}[}r@{,\hspace{0.35em}}r@{]}@{}}
\toprule
Run & Applied & \multicolumn{3}{c}{Exact match} & \multicolumn{3}{c@{}}{Difference} \\
\midrule
Pipeline, main run & 81.2 & 56.4 & 52.2 & 59.8 & \multicolumn{3}{c@{}}{-} \\
\quad seed 1 & 83.6 & 56.3 & 52.6 & 59.7 & \multicolumn{3}{c@{}}{-} \\
\quad seed 2 & 83.7 & 57.6 & 53.3 & 61.5 & \multicolumn{3}{c@{}}{-} \\
\quad Gemma~4 instead of Qwen & 79.9 & 58.1 & 54.8 & 61.5 & $+1.7$ & $-2.1$ & $5.8$ \\
\quad no dependency planner & 82.0 & 54.1 & 49.7 & 57.7 & $-2.3$ & $-4.4$ & $-0.4$ \\
\quad with reviewed targets & 85.4 & 64.1 & 59.8 & 67.6 & $+7.7$ & $4.2$ & $11.3$ \\
\quad largest token limit & 81.0 & 54.5 & 49.9 & 58.3 & $-1.9$ & $-3.6$ & $-0.3$ \\
Direct editing & 79.3 & 37.2 & 34.1 & 40.5 & $-19.2$ & $-23.0$ & $-14.8$ \\
Rule-based baseline & 23.5 & 16.0 & 13.6 & 18.9 & $-40.4$ & $-44.7$ & $-35.5$ \\
\bottomrule
\end{tabular}
\caption{Results across all 1,862 amendment units (percentages). Difference gives a variant or baseline's exact-match rate minus the main run's (Qwen, seed~0) from unrounded rates, in percentage points. Brackets show 95\% bootstrap intervals testing variation across statute windows, while seed repeats test LLM randomness (Section~\ref{sec:baselines}).}
\label{tab:runs}
\end{table*}

Of the 1,512 applied units, 1,050 matched exactly (69.4\% of applied units; an \emph{exact-match rate} of 56.4\% across all 1,862 units). Among the 141 applied units with a verification warning (Section~\ref{sec:batch}), 109 were mismatches (77.3\%), versus 353 of the 1,371 without one (25.7\%); warnings help prioritize review, but mark only 23.6\% of mismatches. Grouping the 462 mismatches by the first failed criterion gives three classes:

\emph{Wrong target set (183 units).} Eighty-five units missed at least one of their own reviewed targets, 44 had all of their own targets plus an extra node that is no applied unit's reviewed target (no unit's, or only an unapplied unit's), and 54 had both problems (Appendix~\ref{app:runs}).

\emph{Wrong change kind (35).} The right nodes changed in the wrong way: when one unit repealed Civil Code Subsection~312(2) No.~5, LotI retained the node with text "repealed" (German: "weggefallen"), whereas the pipeline removed the node.

\emph{Wrong text (244).} Target set and change kinds were right, but at least one added or directly modified node differed in own text after whitespace normalization, such as writing the equivalent of "the digital services" instead of "digital services" in Civil Code Subsection~312i(1).

\subsection{Baselines and Pipeline Variants}\label{sec:baselines}
Table~\ref{tab:runs} summarizes the main comparisons. Because units in a statute window can share batches and window sizes are skewed (1 to 137), we report 95\% bootstrap intervals rather than a normal approximation, resampling windows 10,000 times within each statute and scoring compared runs on the same drawn windows (Appendix~\ref{app:runs}).

\emph{Rule-based baseline.} Four hand-written rules replace or delete quoted text, repeal a named node or numbered sentence, or append a sentence. Units remain unapplied if no rule fits, the target or text match is ambiguous or missing, or validation fails. The baseline applied 437 units (23.5\%) with 298 exact matches (16.0\%).

\emph{Direct editing.} Given candidate nodes selected from the current statute tree using the unit and surrounding amendment text, we asked Qwen to select targets and propose operations in one step, without planning or verification, while keeping validation (Appendix~\ref{app:runs}). Direct editing applied 1,477 of 1,862 units (79.3\%) and matched 693 exactly (37.2\%, 19.2 percentage points below the pipeline; Table~\ref{tab:runs}), with 37.2\%-38.7\% across seeds~0-2 (Table~\ref{tab:seed_repeats}). Its 784 mismatches comprised 424 wrong target sets, 37 wrong change kinds and 323 wrong texts.

\emph{Pipeline variants.} Besides the largest-token-limit run (Section~\ref{sec:application}), four variants test stability and design choices (Tables~\ref{tab:runs}, \ref{tab:stages}, and~\ref{tab:seed_repeats}). Across seeds~0-2, Qwen matched 1,049-1,073 units exactly (56.3\%-57.6\%). Replacing Qwen with Gemma~4 26B-A4B \citep{google2026gemma4} (\emph{Gemma~4}) gave a similar exact-match rate (58.1\%). Gemma~4 had more rejected plans (175 vs.\ 46-89), fewer target-lookup stops (46 vs.\ 63-64) and more dependency-planning stops (44 vs.\ 21-35; Table~\ref{tab:stages}). Without the dependency planner, the pipeline ran each located operation as its own batch in amendment-law order, reducing exact matches across seeds~0-2 ($-2.3$, $-2.6$, and $-4.5$ points; mean $-3.1$, $-5.3$ to $-1.2$; Table~\ref{tab:seed_repeats}) and adding 57 mismatches at seed~0 ($+3.1$ points, 1.0 to 5.1). Supplying reviewed target paths derived from the later snapshot and restricting each batch to them raised the exact-match rate to 64.1\% ($+7.7$ points, Appendix~\ref{app:runs}).

\subsection{Legal Assessment}\label{sec:severity}
For legal assessment, the two annotators (Section~\ref{sec:linking}) assessed 300 applied units from the main run, drawn at random before annotation (Appendix~\ref{app:annotation}): 196 exact matches and 104 mismatches. Shown both versions of the affected statute text without knowing which came from the pipeline's output and which from the LotI reference, they gave a four-way \emph{verdict} on which implemented the unit correctly (pipeline only, LotI only, both or neither). For any rejected text, they labeled the error \emph{substantive} if it changed legal meaning, scope or a cross-reference target (such as pointing to the wrong subsection) or \emph{non-substantive} if not (such as punctuation, an unexpanded abbreviation, or removing a repealed node where LotI retained "repealed"). They gave the same verdict in 285/300 cases (95.0\%, $\kappa=0.86$).

Both annotators accepted all 196 exact matches. On the 104 mismatches, they agreed in 89 (85.6\%, $\kappa=0.70$), both accepting 29 pipeline texts and both rejecting 60; they disagreed on 15. Of those 29 accepted texts, 23 differed in wording from LotI (in 20 cases both versions were valid and in three LotI had an error). In the other six, the displayed text matched LotI, yet exact match failed because the unit's target set also included a node that is no applied unit's reviewed target. On the 60 rejected texts, they agreed in 88.3\% ($\kappa=0.68$) on whether the error was substantive; across all 104 mismatches, both found 42 substantive errors (51 by at least one). In this sample, an exact match was thus always acceptable, whereas mismatches ranged from acceptable alternatives to substantive errors.

\section{Discussion and Conclusion}
LotI can lag behind legal entry into force, so applications must track when a change takes effect and when it appears online. The pipeline matched 56.4\% of units exactly (64.1\% with reviewed targets), versus 37.2\% for direct editing with the same LLM and 16.0\% for rules, showing why selective automation requires human review. The recorded failing stages show where the 350 unapplied units need manual completion (after checking for changes left by other successful batches). Even applied edits need review: 353 of the 462 mismatches carried no verification warning, and across 104 assessed mismatches both annotators found 42 substantive errors (51 by at least one). To support automated consolidation, we recommend machine-readable amendment laws, stable node identifiers, and explicit metadata linking changes to causing units and separating publication dates from periods in force. Existing frameworks already model such structure and dates, including Akoma Ntoso \citep{oasis2018akn} and the European Legislation Identifier \citep{eli-eu-vocabularies}, while Germany's E-Gesetzgebung program builds on the German Akoma Ntoso profile LegalDocML.de \citep{bundestag2020legaldocml} toward semi-automatic amendment drafting and automatic consolidation \citep{bundestag2024egesetzgebung}. To our knowledge, no such automatic consolidation system is yet in routine use for German federal statutes.

\clearpage
\section*{Limitations}
Timing results cover only linked units, excluding changes incorporated too late to link or never incorporated. When the archive first saved a changed snapshot after the effective date, an on-time classification assumes LotI published the text by the end of its build date (Appendix~\ref{app:timing}). We may therefore underestimate both the share of late units and the delay. Our evaluation covers four German federal statutes, three Qwen seeds each for the pipeline and direct editing, and one seed for the Gemma~4 pipeline. Results may differ for other statutes, jurisdictions, sources or LLMs. Exact match can penalize legally equivalent wording. The legal assessment covers a sample of 300 applied units and cannot establish error rates across all units or whole statutes, and a unit can match even when its batch or another batch introduces an unintended change elsewhere in the statute (Appendices~\ref{app:runs} and~\ref{app:annotation}).

\section*{AI Usage}
Beyond the LLMs used to structure amendment trees before manual correction (Section~\ref{sec:tree}) and evaluated on consolidation (Sections~\ref{sec:application} and~\ref{sec:baselines}), we used generative AI assistants to write and test experiment, analysis, and plotting code, generate tables and figures, draft and edit text, and check internal consistency. Human authors performed the dataset review and linking and all quality and legal assessments (Sections~\ref{sec:linking} and~\ref{sec:severity}). We verified all AI-assisted code, numbers, and text against our experimental outputs and sources, and take full responsibility for the paper.

\bibliography{custom}

\appendix
\section{Timing}\label{app:timing}
\emph{Checks and saved snapshots.} One check log covers the whole archive: checks ran roughly weekly from 10~June~2019 to 29~April~2020 (46 checks) and usually daily from 3~May~2020 to 23~July~2025, with 13 gaps longer than a day (Table~\ref{tab:checks}, top). The archive saved a statute's snapshot only when its XML file changed (438 saves, including unchanged-wording rebuilds skipped in Section~\ref{sec:linking}); under our fetch assumption, a check without a save means the previous file remained online, so save intervals reflect LotI rebuilds rather than check frequency (Table~\ref{tab:checks}, bottom).

\emph{Undetermined and on-time units, and delay bounds.} Of the 55 undetermined units, 54 fell during the roughly weekly checks up to 29~April~2020 and one in a three-day check gap in October~2024. Of the 1,143 on-time units, LotI built the new text for 1,040 the evening before the effective date, for 102 on that date and for one 13 days earlier. For 158 on-time units (all 102 built on the effective date and 56 built the evening before), the archive first saved the snapshot after the effective date, so their on-time label rests on the build date; for no on-time unit did a post-effective-date check show old text. Across the 578 late units, a unit's delay in calendar days runs from its effective date at least to the last check still showing the old text (median 3 days) and, under the build-date assumption, at most to the build date of the changed snapshot (median 7 days). Requiring a saved snapshot by the effective date reclassifies those 158 on-time units as undetermined, raising the late-share upper bound from 35.6\% to 44.5\%, and raises the median-delay upper bound on the 578 late units from 7 to 8 days.

\begin{table}[ht]
\centering\small
\setlength{\tabcolsep}{0pt}
\begin{tabular*}{\columnwidth}{@{\extracolsep{\fill}}lrrrr@{}}
\toprule
Year & Checks & Median gap & Gaps $>1$ day & Longest gap \\
\midrule
2019 & 30 & 8 & 28 & 15 \\
2020 & 253 & 1 & 18 & 8 \\
2021 & 333 & 1 & 4 & 19 \\
2022 & 365 & 1 & 0 & - \\
2023 & 266 & 1 & 2 & 93 \\
2024 & 359 & 1 & 5 & 3 \\
2025 & 115 & 1 & 1 & 90 \\
\bottomrule
\end{tabular*}

\vspace{0.35em}
\begin{tabular*}{\columnwidth}{@{\extracolsep{\fill}}lrrrrr@{}}
\toprule
Statute & Saves & P25 & Median & P90 & Longest \\
\midrule
Civil Code & 139 & 3 & 7 & 39 & 145 \\
Criminal Code & 78 & 4 & 14 & 63 & 198 \\
Income Tax Act & 142 & 2 & 5 & 47 & 121 \\
Commercial Code & 79 & 6 & 16 & 75 & 167 \\
\bottomrule
\end{tabular*}
\caption{Archive checks per year (top) and saved snapshots per statute (bottom), 10~June~2019 to 23~July~2025. Check gaps and consecutive save intervals (25th, 50th and 90th percentiles and longest; all minima 1~day) are in German calendar days. Gaps count toward the later check's year (17 of 18 in 2020 fall in the weekly period); a dash means none exceeded one day.}
\label{tab:checks}
\end{table}

\section{Runs}\label{app:runs}
\begin{table*}[t]
\centering\small
\setlength{\tabcolsep}{4.2pt}
\begin{tabular}{@{}lrrrrrr@{}}
\toprule
 & Main run & Seed 1 & Seed 2 & Gemma~4 & No dependency planner & Reviewed targets \\
\midrule
\multicolumn{7}{@{}l}{\emph{Unapplied units, by recorded stage}} \\
Plan generation: plan rejected & 89 & 70 & 46 & 175 & 89 & 54 \\
Target lookup & 63 & 63 & 64 & 46 & 64 & 0 \\
Dependency planning & 21 & 22 & 35 & 44 & 0 & 28 \\
Validation & 113 & 112 & 117 & 98 & 139 & 171 \\
Execution: token limit & 24 & 7 & 12 & 3 & 9 & 6 \\
Execution: rollback or no change & 40 & 32 & 29 & 8 & 35 & 13 \\
Total & 350 & 306 & 303 & 374 & 336 & 272 \\
\midrule
\multicolumn{7}{@{}l}{\emph{Mismatches among applied units, by first failed criterion}} \\
Wrong target set & 183 & 210 & 197 & 161 & 197 & 77 \\
Wrong change kind & 35 & 32 & 33 & 24 & 69 & 24 \\
Wrong text & 244 & 265 & 256 & 221 & 253 & 296 \\
Total & 462 & 507 & 486 & 406 & 519 & 397 \\
\bottomrule
\end{tabular}
\caption{Diagnostic breakdown across all 1,862 units. Each unapplied unit appears once (at seed~2, one unit with earlier operations failing dependency planning and a later one failing target lookup counts under dependency planning). "Execution: rollback or no change" covers non-limit rollbacks and no-change executions; with reviewed targets, "Validation" includes 78 units rolled back for edits outside the batch's reviewed targets.}
\label{tab:stages}
\end{table*}

\begin{table*}[t]
\centering\small
\begin{tabular}{@{}lcrr r@{\hspace{0.45em}[}r@{,\hspace{0.35em}}r@{]}@{}}
\toprule
Run & Seed & Applied & Exact matches & \multicolumn{3}{c@{}}{Difference} \\
\midrule
No dependency planner & 1 & 1,556 & 1,001 & $-2.6$ & $-5.8$ & $0.2$ \\
No dependency planner & 2 & 1,550 & 989 & $-4.5$ & $-7.7$ & $-1.8$ \\
Direct editing & 1 & 1,543 & 720 & $-17.7$ & $-21.1$ & $-14.0$ \\
Direct editing & 2 & 1,448 & 701 & $-20.0$ & $-24.0$ & $-15.7$ \\
\bottomrule
\end{tabular}
\caption{Qwen seed repeats across all 1,862 amendment units. Applied and Exact matches are counts; Difference is the exact-match rate minus the pipeline's rate at the same seed, in percentage points, with paired 95\% bootstrap intervals (Table~\ref{tab:runs} gives seed~0).}
\label{tab:seed_repeats}
\end{table*}

\emph{Setup.} All Qwen runs used Qwen3.6-35B-A3B-FP8 via vLLM~0.19.0 \citep{kwon2023vllm} with reasoning off, temperature 0.6, top-$p$ 0.95, top-$k$ 20 and compact JSON output. The Gemma~4 pipeline used the main run's stages, sampling settings and token limits at seed~0. Batching LLM requests can change outputs even at fixed seeds. Each run used two GPUs: H200 for the Qwen pipeline runs, A40 for direct editing and the Gemma~4 pipeline. GPU hours for application, excluding scoring, were: on H200, 2.2, 2.0 and 2.2 for the pipeline at seeds~0-2, 2.5, 2.0 and 2.3 for the no-planner runs at seeds~0-2, 2.0 for reviewed targets, and 3.8 for the largest token limit; on A40, 3.0, 3.6 and 2.8 for direct editing at seeds~0-2, 3.6 for direct editing with validation revisions (below), and 4.2 for the Gemma~4 pipeline.

\emph{Main run.} In the pipeline, validation and verification shared a limit of two revisions per operation, and an applied unit carries a verification warning if at least one of its operations does. Across 6,006 LLM calls (including 258 format retries and 54 server retries), twelve calls reached the token limit (eight generating text, four verifying it), stopping 24 units; the longest accepted reply had 4,738 tokens. Six completed text-generation calls affecting 12 units exceeded a separate 24,000-character cap per text or XML field. The 89 rejected plans of Section~\ref{sec:application} named 65 unsupported targets, cited nonexistent line numbers in 20 cases, and were malformed in four. Seventeen of the 350 unapplied units had an operation succeed in another batch.

\emph{Largest token limit.} Raising each call's token limit to the rest of the 262,144-token context window after an upper bound on prompt and schema tokens and a 4,096-token margin (30,598-248,160 tokens, keeping the 24,000-character field cap) did not raise application: 1,509 units were applied versus 1,512 in the main run ($-0.2$ percentage points, $-1.7$ to 1.4). No accepted reply exceeded the main run's limits (longest: 5,442 tokens), whereas five other calls hit their 222,905-247,400-token limits and stopped seven units (81.3\% applied excluding them, vs.\ 82.3\%). Of the 24 units stopped by the main run's limit, six were applied (two exact matches).

\emph{Scoring and outside changes.} Replacing a subtree records all its nodes (including unchanged ones), so a unit's target set can include a node that another batch changed; removed nodes are recorded only when removed explicitly, not when omitted or under a removed parent. Of the main run's 183 wrong target sets, 90 belonged to batches changing a node outside the batch's combined reviewed targets, as did six exact matches whose operations did not record that node. Counting each node once per statute window, the main run's final outputs changed 470 nodes outside all reviewed targets where the reference had no observed change, versus 456 in direct editing; 162 of the 470 were unrecorded removed descendants invisible to unit scores (two exact matches lay in sections with such removals).

\emph{Reviewed targets.} We supplied each unit's reviewed targets to both plan generation and target lookup. Validation allowed a batch to change only nodes that were reviewed targets of at least one unit in that batch. This prevented changes outside those targets. However, the pipeline could still fail to change a node it was supposed to change. This explains all 77 wrong target sets in this run (Table~\ref{tab:stages}).

\emph{Bootstrap intervals.} Resampling whole statute windows keeps shared batches together and avoids assuming normality across skewed windows (1 to 137 units, with as few as 21 windows per statute). Sampling within each statute keeps 43 Civil Code, 29 Criminal Code, 56 Income Tax Act, and 21 Commercial Code windows in every draw rather than shifting the balance across statutes. Without re-running any model, each of the 10,000 draws samples windows with replacement, pools all units of the drawn windows to recompute a run's rate (scoring both runs on the same drawn windows for a difference); the 2.5th and 97.5th percentiles across the draws form the 95\% interval.

\emph{Rule-based baseline.} The four rules of Section~\ref{sec:baselines} act on the targeted node in the current statute tree. Replacement also covers a changed final punctuation mark. Replacing or deleting quoted text leaves the unit unapplied when the string occurs more than once unless every occurrence is specified, and no rule inserts or relabels nodes. The baseline reuses the pipeline's target lookup, dependency planner and validation.

\emph{Direct editing.} We fixed the prompt (released with our code; Section~\ref{sec:data}) and protocol before seed~0 and reused them at seeds~1 and~2 (16,384 tokens per reply and 24,000 characters per XML field, as in the main run), processing units in amendment-law order from each window's earlier snapshot without reviewed targets or the reference. Candidate nodes comprised sections targeted or used to position an insertion, plus other mentioned sections up to 120,000 XML characters in total (or all mentioned sections when none of the former were present), named chapters with their children (or full chapters up to 60,000 text characters for recasts or repeals), and up to two neighboring table-of-contents entries per side. We made no request for 16 units without candidate nodes. For the other 1,846, Qwen could propose up to 24 operations (replace, insert, delete, relabel or update a heading) or decline, with up to two format retries per request, no revisions after failed validation, and atomic application only if all operations passed validation on a test copy.

At seed~0 (1,929 calls: 1,846 initial requests, 82 format retries, one server retry), eight requests hit the token limit, eight remained malformed, Qwen declined 44 edits, and validation failed for 309 units (240 malformed or misplaced XML, 46 path collisions, 23 other errors), leaving 385 units unapplied (including the 16 without candidate nodes); exact match among the 1,477 applied units was 46.9\% (vs.\ 69.4\% in the main run). Of the 424 wrong target sets, 234 included extra nodes that are no applied unit's reviewed targets (199 also missing targets) and 190 only missed targets.

\emph{Direct editing with validation revisions.} In a post hoc seed-0 control sending validation messages back to Qwen for up to two revisions, validation failures fell from 309 to 131; 1,643 units were applied (88.2\%) with 746 exact matches (40.1\%) and 897 mismatches. Its exact-match rate was 2.8 percentage points above direct editing without revisions (1.2 to 4.3) and 16.3 below the main run (12.2 to 20.1).

\section{Dataset Quality and Legal Assessment}\label{app:annotation}
In each task (Tasks~1 and~2, and Task~3 for legal assessment; Section~\ref{sec:severity}), the two annotators (Section~\ref{sec:linking}) independently assessed the same 300 cases, using separate accounts without seeing case sources, expected labels or each other's ratings; we report paired judgments without adjudication. In Tasks~1 and~2, one annotator matched the expected label on all 300 unit texts, 300 effective dates and 300 target nodes, so rows~1-3 of Table~\ref{tab:annotation} also give the other annotator's agreement with those labels.

\begin{table}[!ht]
\centering\small
\setlength{\tabcolsep}{0pt}
\begin{tabular*}{\columnwidth}{@{\extracolsep{\fill}}lrrrr@{}}
\toprule
Judgment & Cases & Agree (\%) & $\kappa$ & $\kappa_{\rm A/B}$ \\
\midrule
1.\ Unit text & 300 & 291 (97.0) & 0.881 & - \\
1.\ Effective date & 300 & 295 (98.3) & 0.967 & - \\
2.\ Target node & 300 & 287 (95.7) & 0.907 & - \\
\quad LotI change correct & 104 & 104 (100) & - & - \\
3.\ Correct-text verdict & 300 & 285 (95.0) & 0.864 & 0.872 \\
\quad Pipeline mismatches & 104 & 89 (85.6) & 0.702 & 0.785 \\
\quad\quad Differing wording & 98 & 83 (84.7) & 0.664 & 0.770 \\
\bottomrule
\end{tabular*}
\caption{Annotator agreement and unweighted Cohen's $\kappa$ (leading numbers give the task; indented rows are subsets). Tasks~1-2 ask whether the shown unit text, effective date (missing counted as wrong) or target node was correct, and, on the 104 targets accepted by both, whether LotI implemented the change correctly (all yes; $\kappa$ undefined). Task~3 showed pipeline and LotI texts randomly as A and B and asked which implemented the unit correctly: $\kappa$ scores pipeline only, LotI only, both or neither, and $\kappa_{\rm A/B}$ scores A only, B only, both or neither.}
\label{tab:annotation}
\end{table}

\noindent\emph{Task~1: Unit text and effective dates.} Each of the 300 sampled units can be verified in one Federal Law Gazette document; the sample includes 24 units effective before publication and 14 unlinked ones (Section~\ref{sec:tree}). Across Section~\ref{sec:linking}'s three 100-unit groups, both annotators confirmed 99/100 dataset texts and 99/100 effective dates (both fields on 98), rejected the erroneous field in 96/100 incorrect LLM outputs from before manual correction (74/76 dates, 22/24 texts; Section~\ref{sec:tree}), and rejected 92/100 errors added on purpose (74/76 dates, 18/24 texts). 

\noindent\emph{Task~2: Target nodes.} Each of the 300 unit-node pairs showed the statute node in the earlier and later snapshots. Only annotators who accepted a target node were asked whether LotI implemented the change there, and each answered yes on every accepted target. Both confirmed 97/100 dataset items (reviewed targets) and rejected 97/100 non-target errors added on purpose. The 100 target mismatches compared nodes recorded by the pipeline with our reviewed targets: 91 nodes recorded outside the unit's reviewed targets (both rejected 85/91), eight reviewed targets missed by the pipeline (both confirmed 7/8, giving 104 accepted targets in Table~\ref{tab:annotation}), and one reviewed target found erroneous when inspecting those mismatches, which both also rejected (1/1; 93/100 on all mismatches).

\noindent\emph{Task~3: Legal assessment.} Before annotation, a fixed seed shuffled the main run's preliminary exact matches and mismatches (946 and 566 units) separately. Excluding ten pilot units, we screened for unambiguous display of the instruction, earlier wording and both versions of the affected text within 750 words (without considering correctness), took the first 150 of the 610 exact matches and 190 mismatches that passed, and randomly labeled pipeline and LotI texts A and B. Finalized after annotation, Section~\ref{sec:application}'s scoring rule scores another applied unit's reviewed targets with that unit, counts empty own text on both sides as matching, and requires no new text for node-only removals (earlier, Figure~\ref{fig:6_amendment_units_to_batch}'s units~A and~B counted as mismatches). This moved 46 sampled mismatches (39, three and four units) to exact matches, giving 196 exact matches and 104 mismatches; both annotators accepted all 196 exact matches and the six mismatches with identical displayed text. Under the final rule, 135 of 462 mismatches passed screening and 104 were assessed (77.0\% of 135, 22.5\% of 462), so counts below cover assessed cases only.

On the 104 mismatches, the annotators individually accepted 35 and 38 pipeline texts (29 by both, 44 by at least one). On the 98 mismatches where the pipeline text differed in wording from LotI, in the 83 agreed cases, both accepted both texts in 20, only LotI in 60 and only the pipeline in three. Across all 300 cases, both rejected four LotI texts, judging three LotI errors substantive and disagreeing on one.

For each rejected text, annotators classified the error as substantive or non-substantive without a separate severity scale (Section~\ref{sec:severity}) and separately marked whether it involved a cross-reference error. On the 60 pipeline texts rejected by both, error classifications agreed in 53 cases (88.3\%, $\kappa=0.685$: 42 substantive, 11 non-substantive, seven split). In the 15 verdict disagreements, the annotator who rejected the pipeline text judged the error substantive in two cases (giving 51 mismatches judged substantive by at least one annotator) and non-substantive in 13, including six where the pipeline removed a repealed node while LotI retained "repealed". Across the 64 texts rejected by both (60 pipeline, four LotI), cross-reference marks agreed on 62 (96.9\%, $\kappa=0.929$), with both marking 20 (19 pipeline, one LotI) and at least one marking 22.

\noindent\emph{Annotators and effort.} Neither annotator helped build the dataset; one passed the first state examination in law and the other holds a bachelor's degree in law. Both annotated as part of their employment and consented to participate and release their ratings; we release the written guidelines and paired ratings (Section~\ref{sec:data}). Summing intervals of at most 15~minutes between consecutive saves across all 900 cases gives estimated times of about 7 and 17~hours.
\end{document}